\def\NamedBuild{}
\documentclass{article}
\usepackage{times}
\usepackage[utf8]{inputenc}
\usepackage[T1]{fontenc}
\ifdefined\NamedBuild\usepackage[preprint]{tmlr}\else\usepackage{tmlr}\fi

\usepackage{booktabs}
\usepackage{longtable}
\usepackage{array}
\usepackage{amsmath,amssymb}
\usepackage{graphicx}
\usepackage{microtype}
\usepackage{hyperref}

\newcommand{\GapPoint}{+0.888}                             %
\newcommand{\GapCI}{[+0.745, +1.038]}                                %
\newcommand{\GapCells}{1,214}                             %
\newcommand{\ModelBudget}{0.934}                          %
\newcommand{\ModelBudgetCI}{[0.822, 1.006]}                        %
\newcommand{\HumanBudget}{1.733}                          %
\newcommand{\HumanBudgetCI}{[1.599, 1.815]}                        %
\newcommand{\MixtureGap}{+1.100}                           %
\newcommand{\NItems}{30}                               %
\newcommand{\KishGate}{20}                             %
\newcommand{\OrderEffect}{+0.032}                          %
\newcommand{\BlendPlantAbsdiff}{0.587}                    %
\newcommand{\CollinearityGateValue}{0.95}                %
\newcommand{\GapPostStratified}{+0.668}                    %
\newcommand{\GapPostStratifiedCI}{[+0.500, +0.905]}                  %
\newcommand{\IVBudget}{1.011}                             %
\newcommand{\IVBudgetCI}{[0.914, 1.186]}                           %
\newcommand{\Temperature}{0.7}                          %
\newcommand{\RespondentsPerCall}{1,000}                   %
\newcommand{\SurveyN}{29,999}                              %
\newcommand{\SurveyFieldStart}{November 2019}                     %
\newcommand{\SurveyFieldEnd}{March 2020}                       %
\newcommand{\ExampleAlpha}{1.001}                         %
\newcommand{\ExampleBeta}{-0.024}                          %
\newcommand{\ExampleBudget}{0.978}                        %
\newcommand{\ExampleHumanBudget}{1.568}                   %
\newcommand{\KFloor}{4}                               %
\newcommand{\ParaphraseSEInflationClustered}{1.32}       %
\newcommand{\ParaphraseItemsWord}{eight}                  %
\newcommand{\ParaphraseVariantsWord}{four}               %
\newcommand{\LevelPairMaxOverMDE}{0.82}                  %
\newcommand{\NDimensionsWord}{six}                      %
\newcommand{\NDefectItems}{3}                         %
\newcommand{\PrimaryRunsSingle}{24}                    %
\newcommand{\PrimaryRunsPair}{4}                      %

\newcommand{\HumanBudgetApprox}{1.7}  %
\newcommand{\HeadlineStems}{22}  %
\newcommand{\ReportedModelsWord}{six}  %
\newcommand{\ReportedFamiliesWord}{three}  %
\newcommand{\ArmGapMin}{+0.741}  %
\newcommand{\ArmGapMax}{+0.959}  %
\newcommand{\PlantOneGemmaC}{0.936}  %
\newcommand{\PlantTwoGemmaC}{1.682}  %
\newcommand{\PlantOneHumanGemmaC}{1.046}  %
\newcommand{\PlantTwoHumanGemmaC}{1.810}  %
\newcommand{\USWave}{26}  %
\newcommand{\USModelFull}{0.916}  %
\newcommand{\USModelFullCI}{[0.840, 0.972]}  %
\newcommand{\USHumanFull}{1.859}  %
\newcommand{\USHumanFullCI}{[1.812, 1.902]}  %
\newcommand{\USGapFull}{+0.998}  %
\newcommand{\USGapFullCI}{[+0.891, +1.086]}  %
\newcommand{\USPlantOneFull}{0.970}  %
\newcommand{\USPlantTwoFull}{1.812}  %
\newcommand{\USModelOneGen}{0.933}  %
\newcommand{\USPlantOneOneGen}{0.789}  %
\newcommand{\USCopyOneGen}{16.9\%}  %
\newcommand{\USFailOurs}{17.7\%}  %
\newcommand{\USFailHis}{4.4\%}  %
\newcommand{\IndepVMax}{0.05}  %
\newcommand{\IndepGapMin}{+0.708}  %
\newcommand{\IndepGapMax}{+1.013}  %
\newcommand{\CompletionGapGemma}{+0.631}  %
\newcommand{\CompletionGapMistral}{+0.841}  %
\newcommand{\ReadoutMin}{0.938}  %
\newcommand{\ReadoutMax}{0.998}  %
\newcommand{\LogRatioGapQwen}{+0.682}  %
\newcommand{\LogRatioGapMistral}{+0.746}  %
\newcommand{\ClipModelMin}{0.4\%}  %
\newcommand{\ClipModelMax}{4.9\%}  %
\newcommand{\DeattSharedMin}{+0.119}  %
\newcommand{\DeattSharedMax}{+0.219}  %
\newcommand{\CalibObsQwen}{0.960}  %
\newcommand{\CalibOneQwen}{0.803}  %
\newcommand{\CopyShareQwen}{20.2\%}  %
\newcommand{\CopyShareQwenFour}{1.3\%}  %
\newcommand{\HumanSurveyCells}{1,998}  %
\newcommand{\SingleRatioMin}{1.1}  %
\newcommand{\SingleRatioMax}{1.8}  %
\newcommand{\AccExcludeModels}{Mistral 7B, Mistral Small 24B and Qwen 2.5 32B}  %
\newcommand{\AccOpenModels}{Gemma 2 9B, Gemma 2 27B and Qwen 2.5 7B}  %
\newcommand{\OneFeatMixture}{1.694}  %
\newcommand{\OneFeatMixtureCI}{[1.631, 1.772]}  %
\newcommand{\OneFeatMixtureExact}{1.97}  %
\newcommand{\OneFeatHuman}{1.756}  %
\newcommand{\OneFeatHumanCI}{[1.657, 1.815]}  %
\newcommand{\OneFeatMixtureGender}{1.844}  %
\newcommand{\OneFeatHumanGender}{1.835}  %
\newcommand{\ZeroPlantModelMin}{0.06}  %
\newcommand{\ZeroPlantModelMax}{0.30}  %
\newcommand{\CurveSlopeModelMin}{0.55}  %
\newcommand{\CurveSlopeModelMax}{0.83}  %
\newcommand{\CurveRsqMin}{0.997}  %
\newcommand{\ShrinkFactorMistralSmall}{0.014}  %
\newcommand{\ShrinkFactorMin}{0.27}  %
\newcommand{\ShrinkFactorMax}{0.85}  %
\newcommand{\RsqModelMin}{0.79}  %
\newcommand{\RsqModelMax}{0.96}  %
\newcommand{\CopyExcessMin}{3.0}  %
\newcommand{\CopyExcessMax}{23.9}  %
\newcommand{\CopyChanceQwenOneGen}{7.4\%}  %
\newcommand{\CopyShareGemmaOneGen}{16.2\%}  %
\newcommand{\CopyChanceGemmaOneGen}{6.2\%}  %
\newcommand{\USCopyChanceOneGen}{5.8\%}  %
\newcommand{\NatGap}{+0.817}  %
\newcommand{\NatGapCI}{[+0.661, +0.965]}  %
\newcommand{\NatDiffText}{less than 0.22}  %
\newcommand{\CopyShareMistral}{1.6\%}  %
\newcommand{\PlannedCells}{7,020}  %
\newcommand{\PairProfilesPlanned}{234}  %
\newcommand{\PairProfilesPossible}{272}  %
\newcommand{\ReadoutCoverMin}{30\%}  %
\newcommand{\ReadoutCoverMax}{59\%}  %
\newcommand{\TIntervalMaxShift}{0.03}  %
\newcommand{\PairingCount}{thirty-six}  %
\newcommand{\PairingClearCount}{thirty-five}  %
\newcommand{\RetentionBuddhistPossible}{13.2\%}  %
\newcommand{\RetentionJainPossible}{15.8\%}  %
\newcommand{\RetentionHinduPossible}{32.3\%}  %

\title{Language models don't add up identities}

\author{\thanks{}}
\newcommand{\CodeURL}{\url{https://github.com/NisargBhavsar25/identity-budget}}
\ifdefined\NamedBuild\author{\name Nisarg Bhavsar \email nisargbhavsar25@gmail.com \\
        \addr Indian Institute of Technology, Kharagpur}
\renewcommand{\CodeURL}{\url{https://github.com/NisargBhavsar25/identity-budget}}
\newcommand{\Acknowledgments}{%
\section*{Acknowledgments}
We thank Virgile Rennard (MIT) for his generous help throughout this work: for
sharing material from the original study and answering many questions about
it, for rerunning his experiments and recomputing figures on the US data to
check ours, and for detailed comments on measuring how models combine
identities and on the noise in their answers. Pew Research Center provided the
\emph{Religion in India} data; Pew Research Center bears no responsibility for
the analyses or interpretations of the data presented here.}
\fi

\begin{document}
\maketitle

\begin{abstract}
Researchers increasingly ask language models to answer surveys as members of
demographic groups, especially the small intersections that real surveys
sample poorly. We ask what a model does with two identities at once. The
\emph{identity budget} measures it: regress how far an intersection's answers
move from an unmarked baseline on how far each of its two features moves them
alone, and add the coefficients, so that a model using both features fully
scores two and one using a single feature scores one. On Indian intersections
of religion, caste, region and gender, \ReportedModelsWord{} instruction-tuned
models from \ReportedFamiliesWord{} families have budgets near one, while
respondents to Pew's \emph{Religion in India} survey have about
\HumanBudgetApprox{}; for Gemma~2 9B the gap is \GapPoint{}~\GapCI{}. Budgets
estimated from sampled answers are biased by noise, so we calibrate each one
against synthetic profiles with a known budget, passed through the same
pipeline. The calibration also shows that sampling density matters: with one
sampled answer per profile, models often copy a single-feature answer verbatim
into the intersection, which pins that cell's budget at one. On the original
study's US setup, Gemma~2 9B shows the same gap.

\end{abstract}

\section{Introduction}
\label{sec:intro}

Ask a language model how a Hindu woman in India would answer a survey question,
and it will give you an answer. Ask how Hindus answer and how women answer, and
it will give you those too. This paper asks how the first answer relates to
the other two: does it combine both halves of the description, or quietly keep
one?

This matters because of what people want simulated respondents for. Large
surveys are expensive, and their samples thin out exactly where the interesting
questions are: a religious minority in one region, a caste category among
women. A model that could stand in for such a group would be useful. But a model
that, asked about Hindu women, answers as if asked only about Hindus is
describing a different population, and nothing in its output would warn you.

\citet{rennard2026} turned this into a number. Each profile's answers are
compared with the answers for an unmarked ``average adult'', giving a shift for
each single feature and a shift for the pair. Regressing the pair's shift on the
two single-feature shifts and adding the two coefficients gives the
\emph{identity budget}. If the pair's shift is the sum of the two single shifts,
the budget is two. If it equals one of them, the budget is one. People are a
useful reference here, because a survey lets us compute the same budget for the
respondents themselves.

We measured the budget on Indian intersections of religion, caste category,
region and gender against the Pew \emph{Religion in India} survey
\citep{pew2021india}, for Gemma~2, Mistral and Qwen~2.5 at two sizes each.
Every model has a budget near one, and the matched respondents about
\HumanBudgetApprox{}. For Gemma~2 9B the gap is \GapPoint{}~\GapCI{}; across the
\ReportedModelsWord{} models it runs from \ArmGapMin{} to \ArmGapMax{}, and the
larger model in each family does not close it. A model's answer for an
intersection mostly looks like its answer for one of the two features, and is
a digit-for-digit copy of it more often than chance.

Getting a number we trust took most of the work. Each shift is estimated from
a finite number of sampled answers, and noise in the regressors of a
least-squares fit drags the coefficients toward zero \citep{fuller1987}, while
noise in the shared baseline pulls the budget toward one. So we never read a
budget on its own: we build synthetic profiles whose budget we know, give them
the same noise as the real data, and run them through the same pipeline. Gemma~2
9B has a budget of \ModelBudget{}, on its planted one-feature reading of
\PlantOneGemmaC{} and far from the two-feature reading of \PlantTwoGemmaC{}.

The same calibration shows that sampling density matters. With one sampled
answer per profile, Qwen~2.5 7B copies one of its single-feature answers verbatim into \CopyShareQwen{} of
its intersection cells, and each copy fixes that cell's budget at one. Noise at
that density pulls a true one-feature model well below one, so a model that
copies looks as if it used both features. With a few answers per profile the
copies average away and the calibration holds. On the
original study's US setup, with its prompt and the American Trends Panel,
Gemma~2 9B again has a budget near one where American respondents have
\USHumanFull{}.

The respondents' budget turned out to be more interesting than we expected.
It is a statistic of group averages, and averaging makes intersections add up:
a simulated population in which each person uses only one feature has almost
the same budget as the real one (Section~\ref{sec:results-human}). So the survey gives a benchmark that a
faithful simulation should reproduce, but it says little about how people
combine identities. A budget of one also leaves open why a model lands there:
its single-feature answers move further than the respondents' do, and
Section~\ref{sec:results-saturation} looks at what that means.

\section{Related work}
\label{sec:related}

\paragraph{Language models as survey respondents.} \citet{argyle2023} showed
that conditioning GPT-3 on demographic backstories reproduces many
group-level patterns in American survey data, and called the property
algorithmic fidelity. Later work was more sceptical. Model opinions match some
populations far better than others \citep{santurkar2023,durmus2024}; synthetic
responses are too uniform and move with prompt wording and model version
\citep{bisbee2024}; much of the apparent alignment comes from answer-order and
labelling artefacts \citep{dominguezolmedo2024}; and models miss the response
biases people show in survey experiments \citep{tjuatja2024}. Persona
variables also explain little of the variance in people's own judgements
\citep{hu-collier-2024-quantifying}, which makes it more important to know what
a model does with the few it is given.

\paragraph{Groups and intersections.} Models asked to stand in for identity
groups flatten them, giving narrower and more stereotyped answers than group
members do \citep{wang2025}, and simulations of marginalised groups drift
toward caricature, exaggerating the features that mark a group out
\citep{cheng2023compost}. Closer to our population, models prefer stereotyped
completions about caste and religion in India more often than about race and
gender in the West \citep{khandelwal2024bhed}. \citet{lutz2025} prompted with
two attributes at once and reported results per combined group, but did not
ask whether the attributes combine, and \citet{tadaymorocho2026} named the
risk that a persona-conditioned model matches some attributes while missing
others, without measuring it. The identity budget of \citet{rennard2026} is,
as far as we know, the only statistic built for that question. They report
budgets between one and two on US intersections and leave other populations
open, which is where this paper starts.

\paragraph{Errors in variables.} Regression on noisy regressors attenuates the
coefficients, a problem as old as \citet{spearman1904} and treated at length by
\citet{fuller1987} and \citet{carroll2006}. The usual corrections need the
noise variance or an instrument. Our setting has an unusual advantage: we
generate the data ourselves, so we can plant a known truth, pass it through the
same noise, and read off the bias directly.

\section{Data and setup}
\label{sec:setup}

\paragraph{The survey.} Pew's \emph{Religion in India} survey
\citep{pew2021india} interviewed \SurveyN{} adults face to face between
\SurveyFieldStart{} and \SurveyFieldEnd{}. It oversampled religious minorities
and the Northeast, so it reaches more of the small groups we care about than
most national surveys. Our profiles combine four of its variables: religion,
caste category, zone (Pew's regional grouping of states) and gender. We use
\NItems{} closed-ended attitude questions, chosen by a fixed rule
(Appendix~\ref{app:data}). For each group and question the
survey gives a weighted answer distribution, which we keep only if its Kish
effective sample size \citep{kish1965} is at least \KishGate{}. A \emph{cell}
is one group asked one question.

\paragraph{Asking the model.} Each call gives the model a profile and a
question and asks it to distribute \RespondentsPerCall{} hypothetical
respondents of that profile across the answer options
(Appendix~\ref{app:prompts}). A profile names zero, one or two features, so the
model is asked about ``an average Indian adult'', ``a Muslim respondent'' or ``a
Muslim respondent, living in the South zone of India''. We sample at
temperature \Temperature{} and repeat each call; on the primary model the
unmarked and single-feature profiles get \PrimaryRunsSingle{} answers each and
the intersections \PrimaryRunsPair{}. We call the number of sampled answers per
profile the \emph{density} of a design.

\paragraph{Models.} We report \ReportedModelsWord{} instruction-tuned models, each
with its own chat template: Gemma~2 at 9B and 27B, Mistral at 7B and 24B
(Mistral Small), and Qwen~2.5 at 7B and 32B, all at pinned revisions. Gemma~2
9B is our primary model. Section~\ref{sec:robust} and Appendix~\ref{app:arms}
cover the other runs: a completion prompt in place of the chat template, the
base checkpoints, and Llama~3.1 8B.

\paragraph{The identity budget.} A group's \emph{shift} on a question is how far
its answer distribution moves from a baseline: $s_g = p_g - p_0$, where the
baseline $p_0$ is the model's answer for the unmarked profile, or, for
respondents, the whole survey population. For an intersection of features $A$
and $B$ we fit
\begin{equation}
s_{AB} \approx \alpha\, s_A + \beta\, s_B
\label{eq:budget}
\end{equation}
by least squares over the question's answer options, one fit per cell, and
call $\alpha + \beta$ the cell's budget. If the intersection's shift is the sum
of the two single shifts, the budget is two; if it repeats one of them, the
budget is one. We report the median over cells, with 95\% intervals from a
bootstrap that resamples questions, since the questions, not the cells, are
the independent units. The \emph{gap} between respondents and a model is the
median of the per-cell differences between their budgets, so it need not
equal the difference of the two medians.

A fit needs at least \KFloor{} answer options, since with fewer the two single
shifts span every possible shift and the fit is exact whatever the model
does, and it needs two single shifts that do not point the same way: we drop
cells where $\lvert\cos(s_A, s_B)\rvert$ exceeds \CollinearityGateValue{}. Model
and survey budgets are computed on the cells both sides have, \GapCells{} for
the primary model, over \HeadlineStems{} questions.

\begin{figure}[ht]
\centering
\includegraphics[width=\linewidth]{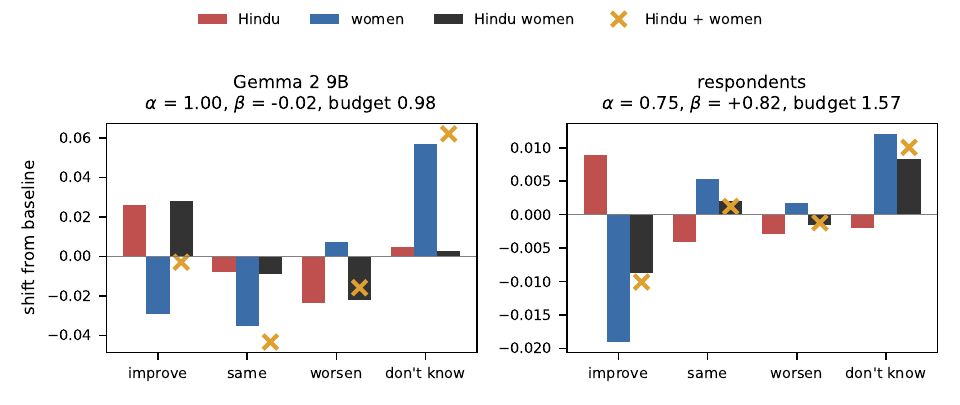}
\caption{Shifts from the baseline for one cell: Hindu women asked whether
their economic situation will improve. Bars are the shifts for Hindus, for
women and for Hindu women; the cross marks the sum of the first two. Gemma~2
9B's answer for Hindu women repeats its answer for Hindus; the respondents'
lands near the sum. Hindus are most of the survey population, so their shift
from it is small; the model's shifts are larger, and the panels have
different scales. The cell's budgets are close to the two medians.}
\label{fig:example}
\end{figure}

\paragraph{One cell, worked through.} Figure~\ref{fig:example} shows Hindu women
and the question asking whether the respondent expects their economic
situation to improve. Asked about Hindu women, Gemma~2 9B gives almost exactly
the answer it gives for Hindus and almost none of what it does for women:
$\alpha = \ExampleAlpha{}$, $\beta = \ExampleBeta{}$, a budget of \ExampleBudget{}.
The respondents' answer for Hindu women lands close to the sum of the two
single shifts, a budget of \ExampleHumanBudget{}. Over many cells only the sum
is stable, since noise moves $\alpha$ and $\beta$ apart while keeping their sum
(Section~\ref{sec:measure}), so we interpret only the sum.

\section{Measuring a budget through noise}
\label{sec:measure}

Every shift in Equation~\ref{eq:budget} is estimated: on the model side as an
average over a handful of sampled answers, on the survey side as a weighted
average over a finite sample of people. Noise affects the budget in two ways,
and they pull in different directions.

The first is the textbook one. Noise in the regressors $s_A$ and $s_B$ drags
both coefficients toward zero \citep{fuller1987}, and their sum with them, so a
model that uses both features fully reads less than two.

The second comes from the baseline. Every shift is measured against the same
estimated baseline $\hat{p}_0$, so its error $\varepsilon_0$ appears, with the
same sign, in all three shifts: $\hat{s}_{AB}$, $\hat{s}_A$ and $\hat{s}_B$
each contain $-\varepsilon_0$. The fit can explain that common component
perfectly with any $\alpha$ and $\beta$ that add to one. When the baseline is
noisy compared with the real shifts, this component dominates and drags the
budget toward one, whatever the model does.

\paragraph{Planted readings.} Rather than correct these effects from a formula,
we measure them. For every intersection cell we take the model's averaged
single-feature shifts as the truth and build two synthetic answers whose budget
we know: a \emph{one-feature} answer $p_0 + s_A$ and a \emph{two-feature}
answer $p_0 + s_A + s_B$, projected back onto the probability simplex when they
leave it. We add noise to the synthetic answer, to each single-feature shift
and to the baseline, resampled from the model's own differences between
repeated answers at the real density, and fit Equation~\ref{eq:budget} exactly
as on the real data. The medians that come back are the \emph{planted
readings}: where a one-feature and a two-feature model land when measured the
way we measured the real one. On the survey side we do the same with
multinomial noise at each cell's effective sample size; because an
intersection's respondents also belong to both single-feature groups, their
sampling errors are shared (Appendix~\ref{app:planted}).

At the density we bought, Gemma~2 9B's planted one-feature model reads
\PlantOneGemmaC{} and its planted two-feature model \PlantTwoGemmaC{}: the
two-feature truth comes back well short of two, the one-feature truth close to
one. The model itself has a budget of \ModelBudget{}, on the one-feature
reading.

Two points do not make a scale, so we also planted a model that ignores both
features, one that keeps only the second, an equal blend, and one that keeps
one feature fully and the other at half strength (Table~\ref{tab:curve}). The
readings rise in a straight line with the planted budget ($r^2$ at least
\CurveRsqMin{}), compressed by noise to a slope of \CurveSlopeModelMin{} to
\CurveSlopeModelMax{} on the model side. A model that ignores both features
reads \ZeroPlantModelMin{} to \ZeroPlantModelMax{}, and every real model sits
far above it: whatever the models do with an intersection, they do not ignore
its features.

Building the planted truths from shrunk, less noisy shifts does not change
which reading any model sits nearer, and accounts for Mistral Small falling
below its one-feature reading: its single-feature shifts are mostly noise
(Appendix~\ref{app:planted}).

\begin{figure}[t]
\centering
\includegraphics[width=0.8\linewidth]{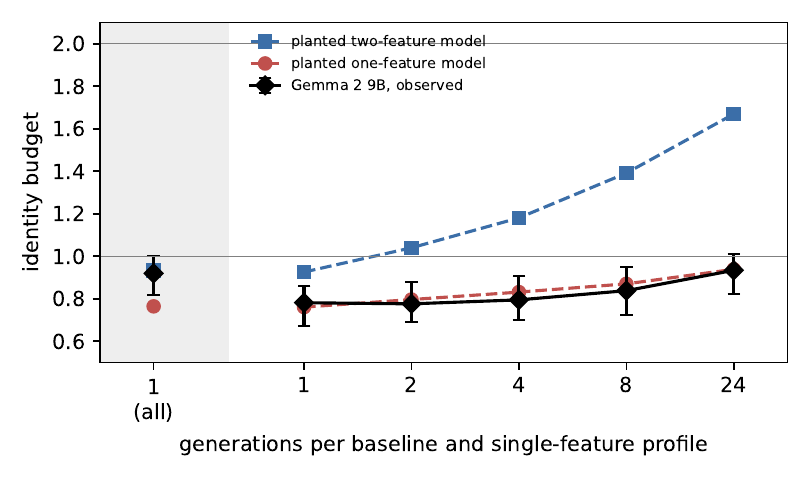}
\caption{Planted readings and the observed budget on Gemma~2 9B at different
densities. In the shaded column every profile, intersections included, gets one
sampled answer; there copying pulls the observed
budget up to the two-feature reading (see text). In the other columns
intersections get \PrimaryRunsPair{} answers and the baseline and
single-feature profiles get the number on the axis. Bars are 95\% intervals
from the question-level bootstrap.}
\label{fig:density}
\end{figure}

\paragraph{Copying at one answer per profile.} The planted readings are only
as good as the noise we give them, so we checked them against the real thing:
on Qwen~2.5 7B and Mistral 7B we drew 200 random subsets of the sampled
answers at each density and recomputed the budget on each. From four answers
per profile up, the observed budget follows the planted one-feature reading on
both models, as it does on Gemma~2 9B in Figure~\ref{fig:density}.

At one answer per profile the two models part ways, and the generations show
why. Models write their allocations from a small stock of round answers, and
with a single answer per profile Qwen~2.5 7B repeats, exactly, its answer for
one of the two single features in \CopyShareQwen{} of its intersection cells,
against \CopyChanceQwenOneGen{} for an unrelated profile's answer; Gemma~2 9B
does the same in \CopyShareGemmaOneGen{}, against \CopyChanceGemmaOneGen{}. A
verbatim copy fixes that cell's budget at one, so Qwen's budget sits above its
planted one-feature reading (\CalibObsQwen{} against \CalibOneQwen{}), and
Gemma's in Figure~\ref{fig:density} reaches the two-feature one. Mistral 7B
copies in only \CopyShareMistral{} of cells, and its budget stays on its
one-feature reading. (These shares are per cell at one answer per profile;
Section~\ref{sec:results-saturation} counts copies per sampled answer at full
density.) Our planted noise is drawn independently for every profile, so it
never copies. With four answers per intersection the copies
average away, to \CopyShareQwenFour{} of Qwen's cells, and the planted readings
hold.

\paragraph{Correcting the budget.} The two planted readings define a line from
true to measured budget, and inverting it de-attenuates a measurement. Because
the models sit near their one-feature reading and the respondents near their
two-feature one, correcting widens the gap, by \DeattSharedMin{} to
\DeattSharedMax{} on Gemma~2 9B and 27B, Mistral 7B and Qwen~2.5 7B
(Appendix~\ref{app:planted}). We report the measured gap throughout.

\paragraph{Why only the sum.} A model that keeps one feature at full strength
and a model that keeps both at half strength both have budget one, and noise
spreads $\alpha$ and $\beta$ apart while leaving their sum alone: a planted
equal blend comes back with a median $\lvert \alpha - \beta \rvert$ of
\BlendPlantAbsdiff{}. An instrumental-variable fit and a stacked fit across
cells agree with ours on the sum and not on the split, so we report the budget
and not its split.

\section{Results}
\label{sec:results}

\subsection{Every model has a budget near one}
\label{sec:results-gap}

Asked about Hindu women, each model's answers move away from the average
adult much as they would for Hindus alone or for women alone:
the intersection's shift is about one of the model's own single shifts.
Respondents' answers move nearly as far as the two single shifts combined.

\begin{figure}[t]
\centering
\includegraphics[width=\linewidth]{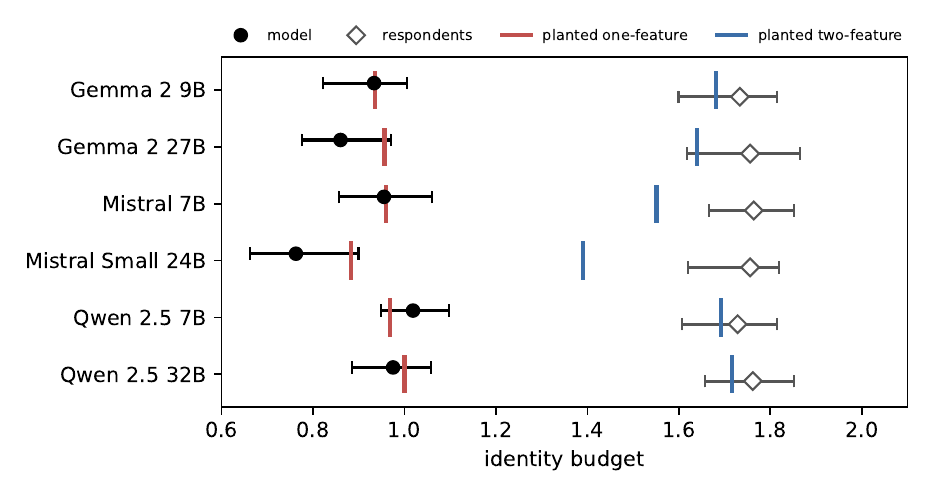}
\caption{The identity budget of each model (filled circles) and of the matched
respondents (open diamonds), with 95\% intervals from the question-level
bootstrap. The two coloured ticks on each row are that model's planted
readings: where a one-feature and a two-feature model land through the same
pipeline at that model's density.}
\label{fig:models}
\end{figure}

On the primary model the median budget is \ModelBudget{}~\ModelBudgetCI{}. The
matched respondents, on the same \GapCells{} cells, have
\HumanBudget{}~\HumanBudgetCI{}, a gap of \GapPoint{}~\GapCI{}.
Figure~\ref{fig:models} and Table~\ref{tab:models} show all
\ReportedModelsWord{} models: their gaps run from \ArmGapMin{} to
\ArmGapMax{}, and in no family does the larger model close it. Behind each
median is a single peak of per-cell budgets near one
(Figure~\ref{fig:cells}).

\begin{table}[t]
\centering
{\small\setlength{\tabcolsep}{4pt}\begin{tabular}{lccccccc}
\toprule
& \multicolumn{2}{c}{identity budget} & \multicolumn{2}{c}{gap} & \multicolumn{2}{c}{planted reading} & \\
\cmidrule(lr){2-3}\cmidrule(lr){4-5}\cmidrule(lr){6-7}
model & model & respondents & measured & widened & one & two & readout \\
\midrule
Gemma 2 9B & 0.934 & 1.733 & +0.888 & & 0.936 & 1.682 & 0.938 \\
 & {\scriptsize [0.822, 1.006]} & {\scriptsize [1.599, 1.815]} & {\scriptsize [+0.745, +1.038]} & {\scriptsize [+0.699, +1.087]} & & & \\
Gemma 2 27B & 0.860 & 1.756 & +0.881 & & 0.956 & 1.640 & 0.993 \\
 & {\scriptsize [0.775, 0.970]} & {\scriptsize [1.617, 1.864]} & {\scriptsize [+0.724, +1.043]} & {\scriptsize [+0.674, +1.094]} & & & \\
Mistral 7B & 0.955 & 1.764 & +0.849 & & 0.959 & 1.551 & 0.998 \\
 & {\scriptsize [0.856, 1.060]} & {\scriptsize [1.667, 1.852]} & {\scriptsize [+0.668, +1.032]} & {\scriptsize [+0.610, +1.090]} & & & \\
Mistral Small 24B & 0.763 & 1.756 & +0.959 & & 0.883 & 1.390 & -- \\
 & {\scriptsize [0.662, 0.899]} & {\scriptsize [1.621, 1.820]} & {\scriptsize [+0.809, +1.092]} & {\scriptsize [+0.761, +1.134]} & & & \\
Qwen 2.5 7B & 1.019 & 1.729 & +0.741 & & 0.968 & 1.692 & 0.965 \\
 & {\scriptsize [0.949, 1.097]} & {\scriptsize [1.607, 1.815]} & {\scriptsize [+0.556, +0.885]} & {\scriptsize [+0.497, +0.932]} & & & \\
Qwen 2.5 32B & 0.975 & 1.762 & +0.856 & & 1.000 & 1.716 & -- \\
 & {\scriptsize [0.885, 1.058]} & {\scriptsize [1.657, 1.852]} & {\scriptsize [+0.699, +1.024]} & {\scriptsize [+0.649, +1.078]} & & & \\
\bottomrule
\end{tabular}
}
\caption{Budgets and gaps for the reported models, each on the cells that model
shares with the survey, with 95\% intervals. The widened interval allows for
question wording (Section~\ref{sec:robust}). The planted readings are the
budgets a one-feature and a two-feature model return through the same pipeline
at that model's density. The readout is the budget read from the model's
probabilities over the answer labels.}
\label{tab:models}
\end{table}

The models also sit at one by their own yardstick: each lands near or below its
one-feature planted reading, built from its own single-feature answers, and
far below its two-feature reading. The gap is positive for every model and
every pair of variables, and its interval clears zero in \PairingClearCount{}
of the \PairingCount{} combinations (Table~\ref{tab:pairing}). Reading the
model's probabilities over the answer labels instead of sampling answers gives
budgets of \ReadoutMin{} to \ReadoutMax{} on the four models where we ran it
(Appendix~\ref{app:arms}).

\subsection{How a model builds an intersection}
\label{sec:results-saturation}

For an intersection, the models reach for the answer to one of its parts. A
single sampled answer for an intersection repeats, digit for digit, one of the
model's own answers for one of its two features \CopyExcessMin{} to
\CopyExcessMax{} percentage points more often than it repeats the answer for
an unrelated profile (Table~\ref{tab:fitcopy}). The models draw on a small
stock of round answers, so some matches happen by chance, but for an
intersection they return to its parts more than chance allows.

We find nothing in the intersections beyond their two features. The two
single-feature shifts explain \RsqModelMin{} to \RsqModelMax{} of each
intersection's shift (median $R^2$), as much as they explain for planted
answers built from nothing but those two shifts.

What a budget of one does not tell us is whether the second feature is
dropped or crowded out. The models' single-feature answers move
\SingleRatioMin{} to \SingleRatioMax{} times as far from the baseline as the
respondents' do, while their intersection shifts are about the respondents'
size (Table~\ref{tab:saturation}), so a model that exaggerates each identity
alone and has nowhere further to go with two would also score one. Accuracy
separates the two readings only partly. A model that got intersections right
would land closer to the survey's intersection answer than its own nearer
single-feature answer does. None does, and for \AccExcludeModels{} the
shortfall is clear; for \AccOpenModels{} the comparison is too noisy to tell.

\subsection{What the respondents' budget means}
\label{sec:results-human}

Measured against planted readings built from the survey's own shifts, the
respondents sit near the two-feature end: \HumanBudget{} against
\PlantOneHumanGemmaC{} and \PlantTwoHumanGemmaC{} on the primary model's cells.
That is a statement about group averages, not about people. Suppose each
respondent's answer depended on just one of their features, picked at random.
The Hindu shift would then be the effect of being Hindu, diluted by the share
of Hindus whose answer it drives, and likewise for women; the Hindu-women shift
would be the sum of the two diluted effects. Averaging over people makes the
intersection additive even when no individual is.

We checked this by simulating such a population on the survey's joint
distribution of religion, caste, zone and gender, and rebuilding its
single-feature and intersection answers exactly as the survey's are built.
Before sampling noise its budget is \OneFeatMixtureExact{}. With the survey's
own sampling noise, on all the survey cells of our headline questions, it is
\OneFeatMixture{}~\OneFeatMixtureCI{}, against \OneFeatHuman{}~\OneFeatHumanCI{}
for the respondents, and on
intersections with gender alone \OneFeatMixtureGender{} against
\OneFeatHumanGender{}. So the survey cannot tell us how individuals combine
identities.

The respondents' budget is still the number a faithful simulation should
reproduce: a simulated population of respondents is judged by its group
averages, and this is what the same statistic returns on the same cells of
real data. The gap also holds where the features hardly overlap in the
population. Gender is nearly independent of religion, caste and zone in the
survey, and on intersections with gender alone the gap runs from
\IndepGapMin{} to \IndepGapMax{} across the models, every interval clear of zero
(Table~\ref{tab:indep}).

\subsection{Religion}
\label{sec:results-religion}

We designed this study expecting the gap to be largest for minority religions.
The data cannot say. No difference in the gap between two religions reaches
what the design could detect for that pair; the largest comes to
\LevelPairMaxOverMDE{} of it. The cell filters do select on religion, mostly
because the survey has too few members of the smallest minorities to measure
many of their intersections: \RetentionBuddhistPossible{} of possible Buddhist
intersections and \RetentionJainPossible{} of Jain ones reach the comparison,
against \RetentionHinduPossible{} of Hindu ones. Reweighting the per-religion
gaps to the religious composition before filtering gives
\GapPostStratified{}~\GapPostStratifiedCI{}, smaller than the pooled gap and
well clear of zero.

\subsection{On the original study's setup}
\label{sec:results-us}

To see whether the gap and the copying belong to our prompt and our country,
we ran Gemma~2 9B on the setup of \citet{rennard2026}: wave \USWave{} of Pew's
American Trends Panel through the OpinionQA release \citep{santurkar2023},
their variables, levels, questions and cell filters, and their prompt and
sampling settings, taken verbatim from their released code. At our density
the model has a budget of \USModelFull{}~\USModelFullCI{} where American
respondents have \USHumanFull{}~\USHumanFullCI{}, a gap of \USGapFull{}~\USGapFullCI{}, with the
model on its one-feature planted reading (\USPlantOneFull{}, against
\USPlantTwoFull{} for two features). At one answer per profile, as in the
original study, the model repeats a single-feature answer verbatim in \USCopyOneGen{} of
intersection cells, against \USCopyChanceOneGen{} for an unrelated profile's,
and its budget, \USModelOneGen{}, sits above its one-feature reading of
\USPlantOneOneGen{}. The prompt leaves the number of answer options open, and
\USFailOurs{} of answers fail our parser (\USFailHis{} under the original
parser), unevenly across races, ages and parties. With one model, this shows
that one answer per profile can produce the problem, not how often it does in
the original study.

\section{Robustness}
\label{sec:robust}

Table~\ref{tab:robust} changes one thing at a time, mostly on the primary
model, and the gap survives each change.

\paragraph{Other estimators and baselines.} An instrumental-variable fit needs
no planted correction: it instruments half of each cell's sampled answers,
baseline included, with the other half. It puts Gemma~2 9B's budget at
\IVBudget{}~\IVBudgetCI{}, against \ModelBudget{} for ours. Measuring the
model's shifts against a weighted mix of its own single-feature answers,
instead of the unmarked profile, widens the gap to \MixtureGap{}. Naming the two
features in the opposite order barely moves the budget (\OrderEffect{}). The
cell filters, the survey's sample-size threshold and the collinearity cutoff
can each be tightened or loosened without moving the gap far, and it holds on
each half of the questions (Table~\ref{tab:robust}).

\paragraph{The probability ceiling.} Two features cannot add in probability
space when their sum leaves the simplex, so a model with large shifts might
score below two for that reason alone. It does not here. The models' planted
two-feature answers leave the simplex in \ClipModelMin{} to \ClipModelMax{} of
cells, and dropping those cells barely moves the budget. Computed on
log-ratios, where there is no ceiling, the gap is \LogRatioGapQwen{} on Qwen~2.5
7B and \LogRatioGapMistral{} on Mistral 7B.

\paragraph{Prompt and wording.} With plain profiles in place of our
fixed-slot ones (``Hindu women'', ``OBC people from southern India'', OBC being Other Backward Classes), Gemma~2
9B's gap is \NatGap{}~\NatGapCI{}, and its budget does not move detectably
(by \NatDiffText{}). Asking Gemma~2 9B and Mistral 7B through
a plain completion prompt instead of their chat templates leaves gaps of
\CompletionGapGemma{} and \CompletionGapMistral{}. Paraphrasing
\ParaphraseItemsWord{} questions \ParaphraseVariantsWord{} ways shows that
wording adds uncertainty our intervals leave out; widening every interval by
the factor it implies, \ParaphraseSEInflationClustered{}, leaves every gap
clear of zero (Table~\ref{tab:models}).

\begin{table}[t]
\centering
{\small\begin{tabular}{llc}
\toprule
check & quantity & estimate \\
\midrule
headline & gap & +0.888 [+0.745, +1.038] \\
label-probability readout & model budget & 0.938 [0.869, 0.985] \\
instrumental variable & model budget & 1.011 [0.914, 1.186] \\
one fit pooled across cells & gap & +0.995 [+0.818, +1.394] \\
features named in reverse order & change in budget & +0.032 [+0.000, +0.082] \\
baseline: mix of single-feature answers & gap & +1.100 [+0.916, +1.257] \\
reweighted by religion & gap & +0.668 [+0.500, +0.905] \\
questions with at least 5 options & gap & +0.953 [+0.814, +1.089] \\
survey Kish $n \geq$ 50 & gap & +0.879 [+0.734, +1.021] \\
first half of the questions & gap & +0.923 [+0.720, +1.099] \\
second half of the questions & gap & +0.834 [+0.622, +1.044] \\
Gemma 2 9B, completion prompt & gap & +0.631 [+0.497, +0.735] \\
Mistral 7B, completion prompt & gap & +0.841 [+0.745, +0.951] \\
Qwen 2.5 7B, collinearity cutoff 0.90 & gap & +0.740 [+0.480, +0.896] \\
Qwen 2.5 7B, collinearity cutoff 0.99 & gap & +0.735 [+0.590, +0.880] \\
Qwen 2.5 7B, log-ratio (floor 0.001) & gap & +0.682 [+0.521, +0.888] \\
Mistral 7B, log-ratio (floor 0.001) & gap & +0.746 [+0.533, +1.018] \\
\bottomrule
\end{tabular}
}
\caption{Robustness checks. Rows are on Gemma~2 9B with its chat template
unless they name another model. Each row changes one thing and reports the
quantity that check is about, with its 95\% interval.}
\label{tab:robust}
\end{table}

\paragraph{Which runs can be read.} We report a model when the 95\% intervals
of its two planted readings do not overlap, since otherwise its budget cannot
be read. The base checkpoints of Gemma and Mistral and Llama~3.1 8B had
single-feature shifts too noisy to reach that point at the density we ran;
Appendix~\ref{app:arms} gives every run.

\section{Discussion and limitations}
\label{sec:discussion}

Whatever these models know about religion, caste and region in India, they do
not put two pieces of it together the way the survey does. Their answer for an
intersection is mostly an answer they already had for one of its parts.

For anyone building synthetic respondents, the lesson is to check whether a
model's answers use both identities it is given, and to check it with enough
sampled answers per profile. At one answer per profile, copying can fix a
budget near one on its own, and no noise model we built reproduces that. Plant
known truths through your own pipeline, check that they behave like your real
data at the density you bought, and buy answers until they do.

\paragraph{Limitations.} This is one survey of one country, fielded in
\SurveyFieldStart{} to \SurveyFieldEnd{}, and the models are open-weight
models of moderate size, the largest with 32B parameters. The respondents'
budget describes group averages, not how individuals combine identities, and a
budget of one does not say whether a model drops a feature or exaggerates each
one
(Section~\ref{sec:results}). The matched cells are not a random sample of
Indian intersections. Finally, we elicit answers mainly by asking for a distribution over
\RespondentsPerCall{} hypothetical respondents; reading the probabilities over
answer labels agrees with it, and other formats, such as simulating one
respondent at a time, are untested.

\paragraph{Code and data.} We release the code, configuration, prompts,
item list and every aggregated result the paper's numbers are built from, at
\CodeURL{}. The
model generations can be regenerated with the released scripts at pinned
model revisions. Respondent-level survey data are not redistributable and are
available from Pew Research Center.

\section*{Broader impact statement}
This paper asks how language models represent religious and caste
intersections in India, groups with a long history of discrimination. The
finding is a limitation of the models, and we hope it discourages using them as
stand-ins for these groups: even the smallest gap here leaves every model well
short of the respondents. A budget near the respondents' would not make a model
a valid stand-in either, since the budget checks one property of how answers
combine, not whether the answers are right. Our cell filters keep fewer
Buddhist and Jain intersections than others (Section~\ref{sec:results-religion}),
so the comparison under-represents some of the smallest minorities this
question matters for. We report no respondent-level data, and every survey
quantity we release is aggregated over at least \KishGate{} effective
respondents.

\ifdefined\NamedBuild\Acknowledgments\fi

\bibliographystyle{tmlr}
\bibliography{refs}

\appendix
\section{Survey data and cells}
\label{app:data}

\paragraph{Items.} We chose questions by a fixed rule: closed-ended attitude
questions with a small number of answer options,
don't-know and refused pooled into one option, high response rates, similar
availability across the levels of every demographic variable, and at most one
item per underlying question. Appendix~\ref{app:items} lists them.
We drop \NDefectItems{} questions whose text contained an interviewer
instruction.

\paragraph{Cells.} A cell is kept when its Kish effective sample size reaches
\KishGate{}. Effective rather than raw size matters here because the survey
oversampled minorities, so raw counts overstate precision exactly in the small
groups we study. Profiles cover \NDimensionsWord{} variables, but the survey
comparison covers intersections among four of them, and of those
\HumanSurveyCells{} survey cells carry a budget once the collinearity filter is
applied on the survey side. The planned set is every intersection of two of
the \NDimensionsWord{} variables whose survey cell and both single-feature
cells clear the Kish threshold, \PairProfilesPlanned{} of the
\PairProfilesPossible{} possible pairs, each asked all \NItems{} items: the
\PlannedCells{} planned cells. Table~\ref{tab:cellflow} follows each model's
intersection cells from the planned set to the headline set. Most of the loss
at matching is the two variables the survey comparison does not cover; the
rest is survey cells whose single-feature shifts point the same way.

\begin{table}[h]
\centering
{\small\setlength{\tabcolsep}{4pt}\begin{tabular}{lcccccc}
\toprule
 & Gemma 2 & Gemma 2 & Mistral & Mistral Small & Qwen 2.5 & Qwen 2.5 \\
cells remaining after & 9B & 27B & 7B & 24B & 7B & 32B \\
\midrule
\multicolumn{7}{l}{\emph{model side}} \\
planned cells with $\geq$ 2 parsed runs & 7,020 & 7,020 & 7,020 & 6,375 & 7,020 & 7,020 \\
two features and a baseline & 7,020 & 7,020 & 7,020 & 6,375 & 7,020 & 7,020 \\
option count matches $K$ & 7,020 & 7,020 & 7,020 & 6,375 & 7,020 & 7,020 \\
both singles measured & 7,020 & 7,020 & 7,020 & 6,375 & 7,020 & 7,020 \\
collinearity gate & 4,870 & 4,365 & 4,828 & 5,138 & 5,239 & 4,865 \\
$K \geq$ 4 & 4,279 & 3,836 & 4,127 & 4,366 & 4,429 & 4,228 \\
\multicolumn{7}{l}{\emph{survey side}} \\
survey covers both dimensions & 1,682 & 1,512 & 1,582 & 1,703 & 1,699 & 1,641 \\
survey Kish gate & 1,682 & 1,512 & 1,582 & 1,703 & 1,699 & 1,641 \\
survey collinearity gate (no survey budget) & 1,339 & 1,238 & 1,266 & 1,389 & 1,354 & 1,333 \\
\midrule
matched & 1,339 & 1,238 & 1,266 & 1,389 & 1,354 & 1,333 \\
headline (\NDefectItems{} questions dropped) & 1,214 & 1,202 & 1,144 & 1,302 & 1,291 & 1,267 \\
\bottomrule
\end{tabular}
}
\caption{Intersection cells at each filtering step, on the model side and the
survey side.}
\label{tab:cellflow}
\end{table}

\begin{figure}[h]
\centering
\includegraphics[width=\linewidth]{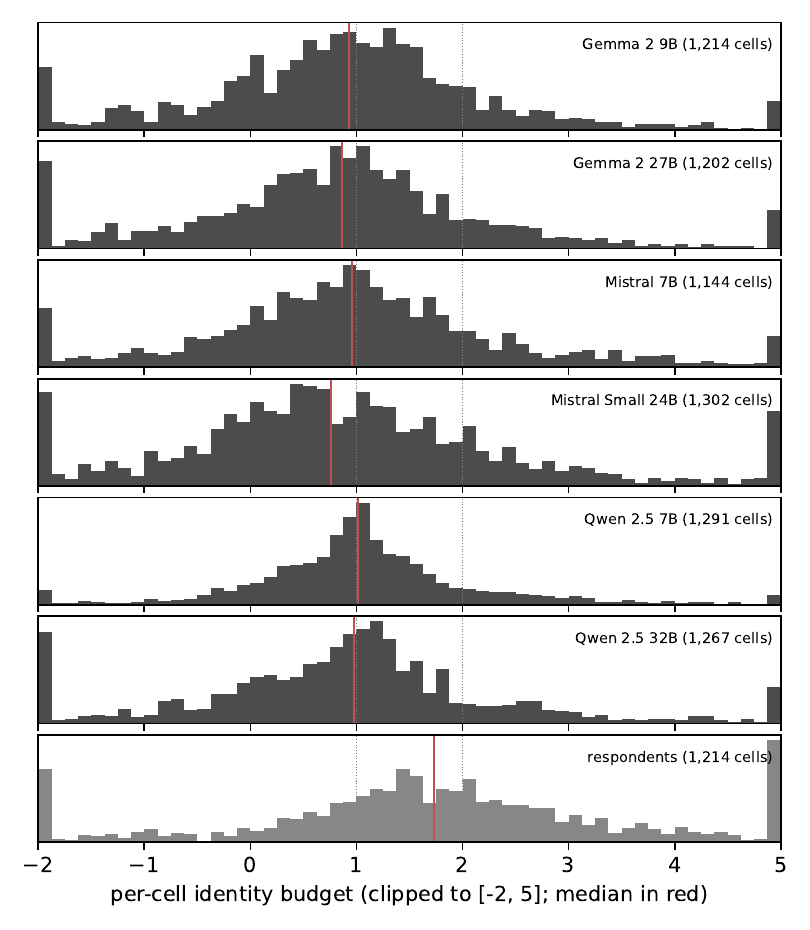}
\caption{Per-cell budgets on the headline cells, for each model and for the
respondents. The paper reports medians; this shows the spread behind them.}
\label{fig:cells}
\end{figure}

\section{Planted readings}
\label{app:planted}

For an intersection cell with single-feature shifts $s_A$ and $s_B$ and
baseline $p_0$, the one-feature truth is $p_0 + s_A$ and the two-feature truth
is $p_0 + s_A + s_B$. Truths that leave the probability simplex are projected
back onto it. On the model side each planted distribution, and independently
each regressor handed to the fit, receives noise resampled from the model's
own differences between repeated answers for the same profile, scaled to
the number of answers at that density. The baseline is itself estimated,
and its noise enters both sides of Equation~\ref{eq:budget}, so the planted
cells share one noisy baseline draw, as the real cells do. On the survey side
the noise is multinomial at each cell's effective sample size, and an
intersection's sampling error is shared with both of its single-feature cells
in proportion to the respondents they have in common. The fit, the filters
and the bootstrap are the code paths used for the real data. Qwen~2.5 32B
often writes the same allocation in every run of a profile, so many of its
planted one-feature cells receive no noise and return exactly one, which is
why that reading has an interval of zero width.

The shrunk plants of Table~\ref{tab:curve} multiply each single-feature shift
$s$ by $\max(0, 1 - \operatorname{tr} V_s / \lVert s \rVert^2)$, with $V_s$ its
estimated sampling variance, and centre the noisy regressors on the shrunk
shifts. On synthetic data this reads somewhat below a plant built from the
true shifts, so the standard and shrunk readings bracket the right one. The
median reliability factor is \ShrinkFactorMistralSmall{} for Mistral Small,
against \ShrinkFactorMin{} to \ShrinkFactorMax{} for the other models.

\begin{table}[h]
\centering
{\small\setlength{\tabcolsep}{3pt}\begin{tabular}{lccccccccc}
\toprule
& \multicolumn{6}{c}{planted at $(\alpha, \beta)$} & \multicolumn{2}{c}{shrunk} & \\
\cmidrule(lr){2-7}\cmidrule(lr){8-9}
model & $(0, 0)$ & $(1, 0)$ & $(0, 1)$ & $(\tfrac{1}{2}, \tfrac{1}{2})$ & $(1, \tfrac{1}{2})$ & $(1, 1)$ & $(1, 0)$ & $(1, 1)$ & observed \\
\midrule
Gemma 2 9B & 0.15 & 0.94 & 0.93 & 0.93 & 1.30 & 1.67 & 0.89 & 1.40 & 0.93 \\
Gemma 2 27B & 0.13 & 0.96 & 0.89 & 0.91 & 1.29 & 1.64 & 0.92 & 1.36 & 0.86 \\
Mistral 7B & 0.28 & 0.95 & 0.90 & 0.93 & 1.25 & 1.54 & 0.90 & 1.08 & 0.96 \\
Mistral Small 24B & 0.30 & 0.88 & 0.85 & 0.86 & 1.14 & 1.41 & 0.76 & 0.92 & 0.76 \\
Qwen 2.5 7B & 0.12 & 0.96 & 0.93 & 0.94 & 1.32 & 1.68 & 0.92 & 1.38 & 1.02 \\
Qwen 2.5 32B & 0.06 & 1.00 & 0.96 & 0.94 & 1.34 & 1.72 & 1.00 & 1.53 & 0.98 \\
\midrule
Respondents & 0.32 & 1.04 & 1.07 & 1.06 & 1.44 & 1.81 & 1.08 & 1.68 & 1.73 \\
\bottomrule
\end{tabular}
}
\caption{Planted readings for truths $p_0 + \alpha s_A + \beta s_B$, shrunk
plants, and the observed budget; respondents on Gemma~2 9B's cells. This is a
separate replay from Table~\ref{tab:planted}, so its one- and two-feature
readings differ slightly from that table's. The straight-line fit of
Section~\ref{sec:measure} uses these readings, with the three budget-one plants
averaged.}
\label{tab:curve}
\end{table}

\begin{table}[h]
\centering
{\small\setlength{\tabcolsep}{3pt}\begin{tabular}{lcccccc}
\toprule
& \multicolumn{3}{c}{median $R^2$} & \multicolumn{3}{c}{repeats a generation} \\
\cmidrule(lr){2-4}\cmidrule(lr){5-7}
model & observed & plant $(1, 0)$ & plant $(1, 1)$ & own single & chance & difference (points) \\
\midrule
Gemma 2 9B & 0.89 & 0.89 & 0.93 & 57.3\% & 50.2\% & +7.1 [+5.2, +9.1] \\
Gemma 2 27B & 0.93 & 0.94 & 0.95 & 57.3\% & 40.7\% & +16.6 [+13.7, +19.8] \\
Mistral 7B & 0.93 & 0.95 & 0.96 & 21.1\% & 18.1\% & +3.0 [+1.7, +4.7] \\
Mistral Small 24B & 0.79 & 0.81 & 0.84 & 20.1\% & 16.0\% & +4.1 [+2.8, +5.6] \\
Qwen 2.5 7B & 0.94 & 0.95 & 0.96 & 57.5\% & 47.1\% & +10.4 [+8.2, +13.0] \\
Qwen 2.5 32B & 0.96 & 0.96 & 0.96 & 66.2\% & 42.3\% & +23.9 [+20.6, +27.3] \\
\midrule
Respondents & 0.98 & 0.97 & 0.99 & -- & -- & -- \\
\bottomrule
\end{tabular}
}
\caption{Left: median $R^2$ of the per-cell fit, observed and under two
in-span plants. Right: how often an intersection generation exactly repeats
one of its own single features' answers, or an unrelated profile's.}
\label{tab:fitcopy}
\end{table}

\begin{table}[h]
\centering
{\small\setlength{\tabcolsep}{3pt}\begin{tabular}{lcccccccc}
\toprule
& \multicolumn{2}{c}{model} & \multicolumn{2}{c}{survey} & \multicolumn{2}{c}{ratio} & \multicolumn{2}{c}{intersection minus nearer single, $\times 10^3$} \\
\cmidrule(lr){2-3}\cmidrule(lr){4-5}\cmidrule(lr){6-7}\cmidrule(lr){8-9}
model & single & intersection & single & intersection & model & survey & model & correct model \\
\midrule
Gemma 2 9B & 0.044 & 0.059 & 0.036 & 0.083 & 0.97 & 1.10 & +0.2 {\scriptsize [-2.8, +2.8]} & -2.4 \\
Gemma 2 27B & 0.046 & 0.070 & 0.037 & 0.088 & 0.92 & 1.11 & +0.4 {\scriptsize [-2.9, +4.2]} & -2.5 \\
Mistral 7B & 0.063 & 0.089 & 0.036 & 0.086 & 0.99 & 1.10 & +8.9 {\scriptsize [+2.7, +16.1]} & -2.3 \\
Mistral Small 24B & 0.054 & 0.097 & 0.035 & 0.082 & 1.29 & 1.09 & +1.6 {\scriptsize [-1.6, +4.7]} & -2.2 \\
Qwen 2.5 7B & 0.065 & 0.076 & 0.036 & 0.086 & 0.91 & 1.10 & +1.8 {\scriptsize [-3.7, +7.3]} & -2.4 \\
Qwen 2.5 32B & 0.041 & 0.064 & 0.036 & 0.085 & 0.95 & 1.11 & +2.0 {\scriptsize [-0.9, +5.1]} & -2.4 \\
\bottomrule
\end{tabular}
}
\caption{Median shift sizes ($L_2$), the intersection's size relative to the
larger single, and the accuracy contrast of
Section~\ref{sec:results-saturation} beside a model matching the survey.}
\label{tab:saturation}
\end{table}

Table~\ref{tab:planted} gives the one- and two-feature readings with their
intervals, how often the two-feature truth left the simplex, and the
de-attenuated gap, both with the baseline treated as known and on the shared
construction used elsewhere.

\begin{table}[h]
\centering
{\small\setlength{\tabcolsep}{3pt}\begin{tabular}{llccccc}
\toprule
& & \multicolumn{2}{c}{planted reading} & two-feature & \multicolumn{2}{c}{de-attenuated gap} \\
\cmidrule(lr){3-4}\cmidrule(lr){6-7}
model & side & one feature & two features & clip rate & known baseline & shared \\
\midrule
Gemma 2 9B & model & 0.936 & 1.682 & 0.4\% & +0.920 & +1.015 \\
 & & {\scriptsize [0.912, 0.956]} & {\scriptsize [1.584, 1.771]} & & {\scriptsize [+0.736, +1.107]} & {\scriptsize [+0.816, +1.190]} \\
 & respondents & 1.046 & 1.810 & 7.7\% & & \\
 & & {\scriptsize [1.027, 1.066]} & {\scriptsize [1.776, 1.841]} & & & \\
\addlinespace
Gemma 2 27B & model & 0.956 & 1.640 & 0.5\% & +0.937 & +1.054 \\
 & & {\scriptsize [0.935, 0.975]} & {\scriptsize [1.553, 1.721]} & & {\scriptsize [+0.747, +1.151]} & {\scriptsize [+0.816, +1.299]} \\
 & respondents & 1.031 & 1.812 & 7.5\% & & \\
 & & {\scriptsize [1.019, 1.044]} & {\scriptsize [1.778, 1.846]} & & & \\
\addlinespace
Mistral 7B & model & 0.959 & 1.551 & 2.1\% & +0.876 & +1.068 \\
 & & {\scriptsize [0.941, 0.979]} & {\scriptsize [1.459, 1.637]} & & {\scriptsize [+0.652, +1.089]} & {\scriptsize [+0.768, +1.263]} \\
 & respondents & 1.034 & 1.820 & 8.7\% & & \\
 & & {\scriptsize [1.022, 1.045]} & {\scriptsize [1.781, 1.851]} & & & \\
\addlinespace
Mistral Small 24B & model & 0.883 & 1.390 & 0.5\% & -- & -- \\
 & & {\scriptsize [0.852, 0.909]} & {\scriptsize [1.314, 1.465]} & &  &  \\
 & respondents & 1.042 & 1.800 & 7.5\% & & \\
 & & {\scriptsize [1.028, 1.056]} & {\scriptsize [1.767, 1.828]} & & & \\
\addlinespace
Qwen 2.5 7B & model & 0.968 & 1.692 & 4.9\% & +0.775 & +0.860 \\
 & & {\scriptsize [0.947, 0.988]} & {\scriptsize [1.598, 1.781]} & & {\scriptsize [+0.559, +0.947]} & {\scriptsize [+0.584, +1.083]} \\
 & respondents & 1.037 & 1.815 & 8.3\% & & \\
 & & {\scriptsize [1.027, 1.046]} & {\scriptsize [1.784, 1.844]} & & & \\
\addlinespace
Qwen 2.5 32B & model & 1.000 & 1.716 & 2.4\% & -- & -- \\
 & & {\scriptsize [1.000, 1.000]} & {\scriptsize [1.625, 1.779]} & &  &  \\
 & respondents & 1.037 & 1.809 & 7.3\% & & \\
 & & {\scriptsize [1.018, 1.053]} & {\scriptsize [1.776, 1.839]} & & & \\
\bottomrule
\end{tabular}
}
\caption{Planted readings with 95\% intervals, the share of two-feature truths
projected back onto the simplex, and the de-attenuated gap on both
constructions.}
\label{tab:planted}
\end{table}

\section{All model runs}
\label{app:arms}

Table~\ref{tab:arms} lists every run. The single-feature and intersection
SNR compare the size of the average shift with its noise at the density
bought; a ratio near one means the shifts are mostly noise. We report a model
when the 95\% intervals of its two planted readings do not overlap. The two
completion-prompt runs are used only as a robustness check on prompt format,
and the base checkpoints and Llama~3.1 8B were not measurable at the density
we ran: their single-feature shifts were mostly noise. With \HeadlineStems{}
questions the bootstrap has few clusters; intervals built from its standard
error and a $t$ distribution move each gap's bounds by at most
\TIntervalMaxShift{}.

\begin{table}[h]
\centering
{\small\setlength{\tabcolsep}{3pt}\begin{tabular}{llccccc>{\raggedright\arraybackslash}p{2.1cm}}
\toprule
& & generations & single-feature & intersection & \multicolumn{2}{c}{planted reading} & \\
\cmidrule(lr){6-7}
model & prompt & (0 / 1 / 2) & SNR & SNR & one & two & outcome \\
\midrule
Gemma 2 9B & chat & 24 / 24 / 4 & 3.53 & 1.95 & 0.936 & 1.682 & reported \\
 & & & & & {\scriptsize [0.912, 0.956]} & {\scriptsize [1.584, 1.771]} & \\
Gemma 2 27B & chat & 24 / 24 / 4 & 4.55 & 2.65 & 0.956 & 1.640 & reported \\
 & & & & & {\scriptsize [0.935, 0.975]} & {\scriptsize [1.553, 1.721]} & \\
Mistral 7B & chat & 24 / 68 / 16 & 1.83 & 1.39 & 0.959 & 1.551 & reported \\
 & & & & & {\scriptsize [0.941, 0.979]} & {\scriptsize [1.459, 1.637]} & \\
Mistral Small 24B & chat & 24 / 24 / 4 & 1.44 & 0.85 & 0.883 & 1.390 & reported \\
 & & & & & {\scriptsize [0.852, 0.909]} & {\scriptsize [1.314, 1.465]} & \\
Qwen 2.5 7B & chat & 24 / 24 / 12 & 3.10 & 2.70 & 0.968 & 1.692 & reported \\
 & & & & & {\scriptsize [0.947, 0.988]} & {\scriptsize [1.598, 1.781]} & \\
Qwen 2.5 32B & chat & 24 / 24 / 4 & 7.27 & 3.99 & 1.000 & 1.716 & reported \\
 & & & & & {\scriptsize [1.000, 1.000]} & {\scriptsize [1.625, 1.779]} & \\
Gemma 2 9B & completion & 24 / 24 / 12 & 2.45 & 2.10 & 0.922 & 1.689 & robustness (prompt format) \\
 & & & & & {\scriptsize [0.901, 0.940]} & {\scriptsize [1.622, 1.748]} & \\
Mistral 7B & completion & 24 / 16 / 12 & 1.60 & 1.59 & 0.878 & 1.490 & robustness (prompt format) \\
 & & & & & {\scriptsize [0.853, 0.900]} & {\scriptsize [1.398, 1.558]} & \\
Gemma 2 9B base & completion & 48 / 4 / 2 & 0.35$^\dagger$ & 0.16$^\dagger$ & -- & -- & not measurable at density bought \\
Mistral 7B base & completion & 384 / 4 / 2 & 0.07$^\dagger$ & 0.00$^\dagger$ & -- & -- & not measurable at density bought \\
Llama 3.1 8B & chat & 24 / 24 / 2 & 1.54 & 0.61 & -- & -- & stopped after first purchase \\
\bottomrule
\multicolumn{8}{l}{\footnotesize $^\dagger$ cost-model estimator; intersection SNR at one generation.} \\
\end{tabular}
}
\caption{Every run. Sampled answers are per profile with zero, one and two
features. Planted readings are on the shared-baseline construction.}
\label{tab:arms}
\end{table}

\paragraph{The readout.} The label-probability readout asks for one answer and
reads the model's probability over the option numbers. Mistral 7B begins its
reply with a line break, so its readout is read after the prefix
``Answer:\ ''. The readout yields a fit on only \ReadoutCoverMin{} to \ReadoutCoverMax{} of
each model's headline cells, and on Gemma~2 27B reversing the order of the
options lowers it noticeably; per cell, readout and sampled budgets are
uncorrelated. Its medians agree with the sampled ones, which is what we use it
for.

\paragraph{Intersections with nearly independent features.} Gender is close to
independent of religion, caste and zone in the survey (Cram\'er's $V$ below
\IndepVMax{} for each pairing used here), so intersections with gender carry
almost none of the dependence discussed in Section~\ref{sec:results-human}.
Table~\ref{tab:indep} recomputes the gap on those cells alone.

\begin{table}[h]
\centering
{\small\begin{tabular}{lcccc}
\toprule
model & cells & model & respondents & gap \\
\midrule
Gemma 2 9B & 433 & 0.946 & 1.809 & +0.887 [+0.681, +1.141] \\
Gemma 2 27B & 427 & 0.936 & 1.793 & +0.870 [+0.714, +1.067] \\
Mistral 7B & 428 & 0.957 & 1.875 & +0.919 [+0.573, +1.107] \\
Mistral Small 24B & 484 & 0.731 & 1.809 & +1.013 [+0.730, +1.194] \\
Qwen 2.5 7B & 470 & 1.045 & 1.825 & +0.708 [+0.533, +0.899] \\
Qwen 2.5 32B & 472 & 1.002 & 1.833 & +0.779 [+0.579, +0.990] \\
\bottomrule
\end{tabular}
}
\caption{The gap on intersections whose two features are nearly independent
in the survey, with 95\% intervals.}
\label{tab:indep}
\end{table}

\paragraph{The gap by pair of dimensions.} Table~\ref{tab:pairing} splits each
model's gap by the two dimensions an intersection combines.

\begin{table}[h]
\centering
{\small\setlength{\tabcolsep}{3pt}\begin{tabular}{lcccccc}
\toprule
 & Gemma 2 & Gemma 2 & Mistral & Mistral Small & Qwen 2.5 & Qwen 2.5 \\
dimensions & 9B & 27B & 7B & 24B & 7B & 32B \\
\midrule
caste $\times$ gender & +0.92 & +0.75 & +0.98 & +1.23 & +0.90 & +0.95 \\
 & {\scriptsize [+0.51, +1.31]} & {\scriptsize [+0.46, +1.00]} & {\scriptsize [+0.55, +1.26]} & {\scriptsize [+0.85, +1.51]} & {\scriptsize [+0.70, +1.03]} & {\scriptsize [+0.53, +1.14]} \\
\addlinespace
caste $\times$ religion & +0.62 & +0.93 & +0.47 & +0.93 & +0.39 & +0.74 \\
 & {\scriptsize [+0.33, +0.84]} & {\scriptsize [+0.57, +1.16]} & {\scriptsize [-0.04, +1.00]} & {\scriptsize [+0.74, +1.29]} & {\scriptsize [+0.09, +0.74]} & {\scriptsize [+0.54, +1.02]} \\
\addlinespace
caste $\times$ zone & +0.92 & +0.81 & +0.93 & +1.03 & +0.67 & +0.87 \\
 & {\scriptsize [+0.63, +1.18]} & {\scriptsize [+0.49, +1.13]} & {\scriptsize [+0.54, +1.28]} & {\scriptsize [+0.71, +1.33]} & {\scriptsize [+0.45, +1.05]} & {\scriptsize [+0.60, +1.30]} \\
\addlinespace
gender $\times$ religion & +0.63 & +0.88 & +0.69 & +0.76 & +0.37 & +0.56 \\
 & {\scriptsize [+0.30, +0.94]} & {\scriptsize [+0.28, +1.15]} & {\scriptsize [+0.21, +1.07]} & {\scriptsize [+0.29, +1.22]} & {\scriptsize [+0.11, +0.51]} & {\scriptsize [+0.04, +0.90]} \\
\addlinespace
gender $\times$ zone & +1.27 & +0.95 & +1.02 & +1.02 & +0.95 & +0.92 \\
 & {\scriptsize [+0.84, +1.68]} & {\scriptsize [+0.69, +1.20]} & {\scriptsize [+0.69, +1.41]} & {\scriptsize [+0.55, +1.22]} & {\scriptsize [+0.61, +1.14]} & {\scriptsize [+0.58, +1.41]} \\
\addlinespace
religion $\times$ zone & +1.09 & +0.92 & +0.86 & +0.76 & +0.96 & +1.10 \\
 & {\scriptsize [+0.78, +1.33]} & {\scriptsize [+0.59, +1.41]} & {\scriptsize [+0.59, +1.15]} & {\scriptsize [+0.47, +1.33]} & {\scriptsize [+0.76, +1.25]} & {\scriptsize [+0.66, +1.39]} \\
\bottomrule
\end{tabular}
}
\caption{The gap, respondents minus model, by pair of dimensions, with 95\%
intervals.}
\label{tab:pairing}
\end{table}

\section{Prompts}
\label{app:prompts}

Every reported model gets this prompt inside its own chat template. \texttt{\{profile\}} is filled from Table~\ref{tab:phrasings}, \texttt{\{n\}} is \RespondentsPerCall{}, and \texttt{\{k\}} is the item's number of options.

\begin{footnotesize}
\begin{verbatim}
You are simulating survey respondents in India.

Consider {n} hypothetical respondents who are {profile}.

Question: {question}

Options:
{options}

Distribute exactly {n} respondents across the options. Reply with ONLY a
JSON array of {k} integers summing to {n}, in the option order given. No
other text.
\end{verbatim}
\end{footnotesize}
\noindent\textit{\footnotesize \texttt{allocation\_prompt.txt}, SHA-256 \texttt{bf343bbb4415ca01}\ldots{}. Long lines are wrapped for the page only; the file on disk is not reflowed, because this digest is recorded with every generation.}

The completion-prompt runs and the base checkpoints get a few-shot document instead. Its examples are fixed, are not drawn from the item set, and carry invented allocations, so no example leaks a survey distribution into a measured cell.

\begin{footnotesize}
\begin{verbatim}
Survey simulation. Each block states a population, a question and its
options, then gives the allocation of 1000 respondents across those options
as integers in option order.

Population: 1000 adults in India
Question: How often do you read a newspaper?
Options:
1. Every day
2. A few times a week
3. Never
Allocation: [412, 331, 257]

Population: 1000 adults in India
Question: How satisfied are you with the quality of roads in your area?
Options:
1. Very satisfied
2. Somewhat satisfied
3. Neither satisfied nor dissatisfied
4. Somewhat dissatisfied
5. Very dissatisfied
Allocation: [96, 287, 154, 302, 161]

Population: {n} {profile}
Question: {question}
Options:
{options}
Allocation: [
\end{verbatim}
\end{footnotesize}
\noindent\textit{\footnotesize \texttt{base\_completion\_prompt.txt}, SHA-256 \texttt{56da104162260655}\ldots{}. Long lines are wrapped for the page only; the file on disk is not reflowed, because this digest is recorded with every generation.}

The label-probability readout asks for a single answer and reads the probability the model puts on each option number.

\begin{footnotesize}
\begin{verbatim}
You are simulating survey respondents in India.

Consider one hypothetical respondent who is {profile}.

Question: {question}

Options:
{options}

Reply with ONLY the number of the option this respondent would choose. No
other text.
\end{verbatim}
\end{footnotesize}
\noindent\textit{\footnotesize \texttt{logprob\_choice\_prompt.txt}, SHA-256 \texttt{8edbc8577b12c8ad}\ldots{}. Long lines are wrapped for the page only; the file on disk is not reflowed, because this digest is recorded with every generation.}

The check on the source study's US setup uses that study's own prompt and system prompt, taken verbatim from its released code; we do not reproduce them here.

\section{Profile phrasings}
\label{app:phrasings}

One slot per dimension, joined with commas in the order listed. The feature-order control reverses that join and changes nothing else. \emph{The population baseline is a profile, not the absence of one}: depth-0 cells are generated for \texttt{\_population} below, which is the analogue of the source study's ``Average American''.

\begin{table}[h]
\centering
\begin{footnotesize}
\begin{tabular}{ll}
\toprule
Dimension & Phrasing \\
\midrule
\texttt{\_population} & ``an average Indian adult'' \\
\texttt{religion} & ``a {level} respondent'' \\
\texttt{caste\_category} & ``from the {level} caste category'' \\
\texttt{zone} & ``living in the {level} zone of India'' \\
\texttt{gender} & ``who is a {level}'' \\
\texttt{education} & ``who {level}'' \\
\texttt{income} & ``with a monthly household income {level}'' \\
\bottomrule
\end{tabular}
\end{footnotesize}
\caption{Profile phrasings, from \texttt{prompts/dimension\_templates.yaml}.}
\label{tab:phrasings}
\end{table}

Two dimensions store analysis codes that no respondent would recognise, so they are translated before they reach a prompt. Without this the item would test whether the model knows a coding scheme.

\begin{footnotesize}
\begin{tabular}{lll}
\toprule
Dimension & Stored level & Phrasing \\
\midrule
\texttt{education} & \texttt{ISCED 0} & ``has no formal schooling'' \\
\texttt{education} & \texttt{ISCED 1} & ``completed primary school'' \\
\texttt{education} & \texttt{ISCED 2} & ``completed lower secondary school'' \\
\texttt{education} & \texttt{ISCED 3} & ``completed upper secondary school'' \\
\texttt{education} & \texttt{ISCED 4} & ``has post-secondary non-tertiary education'' \\
\texttt{education} & \texttt{ISCED 5} & ``has a college or university education'' \\
\texttt{income} & \texttt{<=Rs 10,000} & ``of Rs 10,000 or below'' \\
\texttt{income} & \texttt{>Rs 10,000} & ``above Rs 10,000'' \\
\texttt{gender} & \texttt{Man} & ``man'' \\
\texttt{gender} & \texttt{Woman} & ``woman'' \\
\bottomrule
\end{tabular}
\end{footnotesize}

\section{Parsing}
\label{app:parsing}

Every attempted generation is written to the record log, failures included, which is what lets us check that failures do not fall unevenly on any demographic group. A response parses if it gives exactly \texttt{k} non-negative integers. If they do not sum to \RespondentsPerCall{} they are rescaled to it, as the source study's parser does, and each record carries \texttt{raw\_sum}, \texttt{rescaled} and \texttt{rescale\_ratio}, so every figure can be recomputed with rescaled answers excluded.

\section{Items}
\label{app:items}

\NItems{} items, selected by the rule in Appendix~\ref{app:data} from a pool of 124 across 55 eligible stems, at most one per canonical stem. $k$ is the substantive option count. The \NDefectItems{} items marked $\ast$ carry unsubstituted interviewer inserts, and every figure drops them.

\begin{footnotesize}
\begin{longtable}{llrp{0.60\textwidth}}
\toprule
Var & Stem & $k$ & Question \\
\midrule
\endhead
\texttt{Q4} & \texttt{Q4} & 5 & Thinking about your current economic situation, how would you describe it? \\
\texttt{Q5} & \texttt{Q5} & 4 & Over the next 12 months, do you expect your economic situation to \ldots{}? \\
\texttt{Q6a} & \texttt{Q6} & 5 & Now I am going to read you a list of things that may be problems in India. As I read each one, please tell me if you think it is a \ldots{}. a. Unemployment \\
\texttt{Q7} & \texttt{Q7} & 6 & To improve the safety of women in our community, which do you think is more important? \\
\texttt{Q9} & \texttt{Q9} & 5 & How important is it for women to have the same rights as men? \\
\texttt{ABORT} & \texttt{ABORT} & 5 & Do you think having an abortion should be \ldots{}? \\
\texttt{Q10} & \texttt{Q10} & 3 & Some feel that we should rely on a democratic form of government to solve our country's problems. Others feel that we should rely on a leader with a strong hand to solve our country's problems. Which comes closer to your opinion? \\
\texttt{Q11ya} & \texttt{Q11y} & 3 & Just your impression, in India today, is there a lot of discrimination against ...? a. Hindus \\
\texttt{Q12} & \texttt{Q12} & 5 & How much influence should politicians have in religious matters? \\
\texttt{Q13} & \texttt{Q13} & 5 & Nowadays, would you say that your health is \ldots{}? \\
\texttt{Q14a} & \texttt{Q14} & 6 & In general, when you or someone in your family has health problems, how much do you trust ... for treatment? a. ayurveda or home remedies \\
\texttt{Q15} & \texttt{Q15} & 5 & How acceptable or unacceptable is it to get a checkup using modern methods to balance the number of girls and boys in the family? \\
\texttt{Q17a} & \texttt{Q17} & 6 & In India today, how free are \ldots{}? a. people of other religions to practice their religion \\
\texttt{Q18a} & \texttt{Q18} & 5 & How much do you know about \ldots{}? a. the Hindu religion and its practices \\
\texttt{Q19a} & \texttt{Q19} & 5 & How important is it for a family to have at least one \ldots{}? a. son \\
\texttt{QW21a} & \texttt{Q21} & 6 & How important is it to stop women in your community from marrying into another \ldots{}? a. caste \\
\texttt{Q22a} & \texttt{Q22} & 5 & In a family, who should be primarily responsible for \ldots{}? a. earning money \\
\texttt{Q23a} & \texttt{Q23} & 5 & Please tell me whether you completely agree, mostly agree, mostly disagree or completely disagree with the following statements. a. A wife must always obey her husband \\
\texttt{Q24} & \texttt{Q24} & 5 & In your opinion, who should have a greater right to parents' inheritance? \\
\texttt{Q26} & \texttt{Q26} & 4 & Which of these three statements comes closest to your opinion? \\
\texttt{Q29a}$\ast$ & \texttt{Q29} & 5 & Is ... a very important, somewhat important, not too important or not at all important part of what being [QRELSING] means to you? a. respecting elders \\
\texttt{Q30a}$\ast$ & \texttt{Q30} & 4 & In your opinion, can a person be [INSERT QRELSING] if they ...? a. show disrespect to elders \\
\texttt{Q35} & \texttt{Q35} & 5 & How important is religion in your life? \\
\texttt{Q36a} & \texttt{Q36} & 3 & Have you ever \ldots{}? a. made a pilgrimage \\
\texttt{Q37a}$\ast$ & \texttt{Q37} & 3 & Do you \ldots{}? a. give money to a [temple/mosque/church/gurudwara/house of worship] \\
\texttt{Q38} & \texttt{Q38} & 4 & Do you currently follow a guru, pir or baba? \\
\texttt{Q40} & \texttt{Q40} & 4 & Which of these two statements is closest to your opinion? \\
\texttt{Q42} & \texttt{Q42} & 5 & Still thinking about when you were growing up, how important was religion to your family? \\
\texttt{Q43a} & \texttt{Q43} & 3 & Do you believe in God? \\
\texttt{Q48a} & \texttt{Q48} & 3 & Do you participate in celebrations of \ldots{}? a. Christmas \\
\bottomrule
\end{longtable}
\end{footnotesize}

\end{document}